\documentclass[10pt,twocolumn,letterpaper]{article}

\usepackage[pagenumbers]{cvpr} % To force page numbers, e.g. for an arXiv version

\definecolor{cvprblue}{rgb}{0.21,0.49,0.74}
\usepackage[pagebackref,breaklinks,colorlinks,allcolors=cvprblue]{hyperref}

\def\confName{CVPR}
\def\confYear{2027}

\title{Dual Stream Visual Perception for High-Frame-Rate Video Understanding}

\author{
Yixuan Li$^{1}$ \quad
Guangzhi Sun$^{2}$ \quad
Zhonghao Zhai$^{1}$ \quad
Chao Zhang$^{1}$ \\[4pt]
$^{1}$Tsinghua University \qquad $^{2}$University of Cambridge \\
{\tt\small liyixuan25@mails.tsinghua.edu.cn, cz277@tsinghua.edu.cn}
}

\begin{document}
\maketitle
\begin{abstract}
Mainstream Video Large Language Models (Video-LLMs) rely on a single static image-semantic visual encoder paired with sparse frame sampling. While effective for general scene comprehension, this single-stream paradigm fundamentally struggles with high-frame-rate video understanding: static semantic encoders lack native temporal modeling and remain insensitive to rapid, fine-grained variations even with denser sampling, whereas native video encoders capture continuous dynamics but lack high-level semantic representations. In contrast, the human visual system naturally resolves this tension through two complementary pathways: the ventral pathway for semantic recognition and the dorsal pathway for motion and action perception. Inspired by this biological mechanism, we propose Dual Stream Visual Perception for Video-LLMs, which complements the low-frame-rate semantic ventral stream with a high-frame-rate dorsal stream that captures fine-grained motion and lip dynamics, interleaving both streams along the temporal axis. Extensive experiments demonstrate that our framework achieves mutual reinforcement across general video comprehension, fine-grained action recognition, and lip reading, while exhibiting functional specialization and cooperative behaviors that closely mirror the human visual system.
\end{abstract}    
\section{Introduction}\label{sec:intro}

Recent advances in Large Language Models have catalyzed the rapid development of Video Large Language Models (Video-LLMs), which have achieved strong performance across general video understanding tasks such as video question answering and captioning. To bridge visual signals with language models, mainstream Video-LLMs predominantly adopt a single-stream paradigm that applies sparse frame sampling to a static image-semantic visual encoder \cite{li2024llavaov, zhang2024video, tang2025video, zhang2025videollama, chen2025avocado, xu2025qwen3, bai2025qwen3}. While effective for coarse-grained semantic comprehension, this paradigm faces a fundamental bottleneck in high-frame-rate video understanding, such as fine-grained sports action recognition and lip reading. Although recent efforts attempt to scale up frame sampling alongside token compression or dual-rate pooling \cite{liu2024nvila, li2025improving, qin2025video, sun2025video, xu2024slowfast}, they still process all frames through the same static semantic encoder. Because such encoders are pretrained predominantly for image-level semantics without native spatio-temporal modeling, their frame-level representations remain nearly invariant to rapid, localized movements when the background context is static. Conversely, native video encoders excel at tracking continuous frame-to-frame dynamics, yet lack the high-level semantic alignment required for general visual reasoning.

In contrast to single-stream models, the human visual cortex naturally decouples semantic depth and temporal resolution through a cooperative dual-pathway mechanism, as established by neuroscience and clinical lesion studies \cite{goodale1992separate, goodale1994separate, medina2020impairments, klein2023distinct}. Visual signals from the primary visual cortex diverge into two specialized pathways: the ventral pathway (the ``what'' pathway), which processes high-resolution spatial appearance for object and scene recognition at a low temporal frequency, and the dorsal pathway (the ``where/how'' pathway), which operates at a high temporal resolution to perceive rapid motion and guide actions. Rather than functioning in isolation, these two pathways continuously exchange information, enabling humans to ground rapid temporal dynamics within rich semantic context.

Inspired by this biological mechanism, we propose Dual Stream Visual Perception for Video-LLMs. Retaining the native semantic encoder of the base Video-LLM as a low-frame-rate ventral stream, we introduce a dedicated high-frame-rate dorsal stream built upon two complementary native video encoders: a motion encoder \cite{assran2025v} for global physical actions and a lip encoder \cite{ma2023auto} for fine-grained facial articulation. Both streams process the input video frames directly without any additional preprocessing. To maximize token efficiency, we aggregate consecutive dorsal frames via pairwise temporal merging and fuse the projected motion and lip features via element-wise addition into a single compact token per frame pair. The resulting high-frame-rate dorsal tokens are chronologically interleaved with the low-frame-rate ventral tokens along the temporal axis, allowing the LLM to jointly attend to static semantic anchors and continuous temporal dynamics.

Through systematic empirical analyses, we not only validate the effectiveness of our dual-stream paradigm, but also demonstrate a striking consistency between the learned model behaviors and human visual perception. First, mirroring the double dissociation observed in clinical neuroscience, we show that single-stream models and single-stream inference suffer severe deficits outside their respective domains, whereas combining both streams via chronological interleaving yields bidirectional mutual reinforcement across general and high-frame-rate tasks. Second, we show that directly compressing dorsal tokens into the ventral stream prior to the LLM degrades both representations, whereas keeping both streams distinct via chronological interleaving enables the model to learn a human-like cooperative division of labor, relying on cross-stream synergy that breaks down when either stream is removed at test time. Finally, we show that offloading rapid temporal dynamics to the dorsal stream allows the ventral stream to specialize in high spatial resolution rather than high frame rate, while enabling the model to remain highly robust even under extremely low ventral frame rates where only a few static semantic anchors are available.

Our main contributions can be summarized as follows:
\begin{itemize}
    \item Inspired by the human visual cortex, we propose Dual Stream Visual Perception for Video-LLMs, overcoming the inherent bottleneck of single-stream paradigms by complementing the low-frame-rate semantic ventral stream with a high-frame-rate dynamic dorsal stream.
    \item We design a compact dorsal stream that integrates pretrained motion and lip video encoders without additional preprocessing via pairwise temporal merging and element-wise addition, and chronologically interleaves dorsal and ventral tokens for cross-stream interaction.
    \item Extensive experiments demonstrate mutual reinforcement across general video comprehension, fine-grained action recognition, and lip reading, while verifying that our architecture exhibits functional specialization, cross-stream synergy, and spatial-temporal division of labor consistent with human visual perception.
\end{itemize}
\section{Related Work}\label{sec:related}

\subsection{Dual Stream Visual Perception of Human}

Neuroscience research establishes that after early visual processing, the human cerebral cortex processes visual information in parallel along two interconnected pathways with distinct functional roles \cite{goodale1992separate}. The ventral pathway, projecting from the occipital lobe to the temporal lobe to support ``vision for perception'' (the ``what'' pathway), integrates appearance cues such as shape and color to recognize objects, faces, and scenes across varying viewpoints and illumination. Conversely, the dorsal pathway, extending from the occipital lobe to the parietal lobe to support ``vision for action'' (the ``where/how'' pathway), leverages spatial location, motion dynamics, and real-time visual feedback to perceive rapid movements and guide actions \cite{goodale1992separate}. This functional division is further corroborated by clinical lesion studies demonstrating a double dissociation: patients with ventral damage struggle to visually discriminate object shapes while retaining accurate grasping control, whereas patients with dorsal occipitoparietal damage can recognize shapes but fail to execute accurate hand movements \cite{goodale1994separate}. Crucially, rather than operating in strict isolation, the two pathways exhibit partial functional overlap and continuously exchange information \cite{medina2020impairments}, collaborating to combine semantic object knowledge with dynamic spatial-motor cues for holistic visual comprehension \cite{klein2023distinct}.

\subsection{Video LLMs}

Mainstream Video-LLMs \cite{li2024llavaov, zhang2024video, tang2025video, zhang2025videollama, chen2025avocado, xu2025qwen3, bai2025qwen3} predominantly rely on sparse frame sampling (typically at most 2 FPS) and process each frame independently through a static image encoder \cite{radford2021learning,zhai2023sigmoid,tschannen2025siglip}, inevitably discarding fine-grained high-frame-rate temporal cues. To incorporate denser frame inputs while keeping the sequence length manageable, several recent works have explored token compression and frame fusion strategies. Specifically, F-16 \cite{li2025improving} scales the input up to 16 FPS by merging visual tokens within each one-second interval, while MotionBench \cite{hong2025motionbench} proposes Through-Encoder Fusion to aggregate adjacent frames during visual encoding prior to temporal compression. Similarly, LLaVA-OneVision-2 \cite{an2026llava} introduces a codec-inspired encoder via semantic-difference patch selection, and SlowFast-LLaVA \cite{xu2024slowfast}, drawing inspiration from SlowFast Networks \cite{feichtenhofer2019slowfast} that couple a low-frame-rate branch for spatial semantics with a high-frame-rate branch for rapid motion, adopts a two-branch design pairing a spatially detailed slow branch with a heavily pooled fast branch. Beyond single-encoder token compression, MERV \cite{chung2025unifying} unifies multiple image and video encoders (\eg, SigLIP, DINOv2, and ViViT), yet it aligns all encoders onto a sparse temporal grid (16 feature steps) and fuses them into a single stream via cross-attention. Consequently, existing methods either rely solely on static image encoders or collapse features into a coarse temporal resolution, struggling to capture rapid, continuous variations. In contrast, we interleave a low-frame-rate semantic stream with a high-frame-rate motion and lip stream to resolve high-frame-rate tasks.

\begin{figure*}[t]
    \centering
    \includegraphics[width=\linewidth]{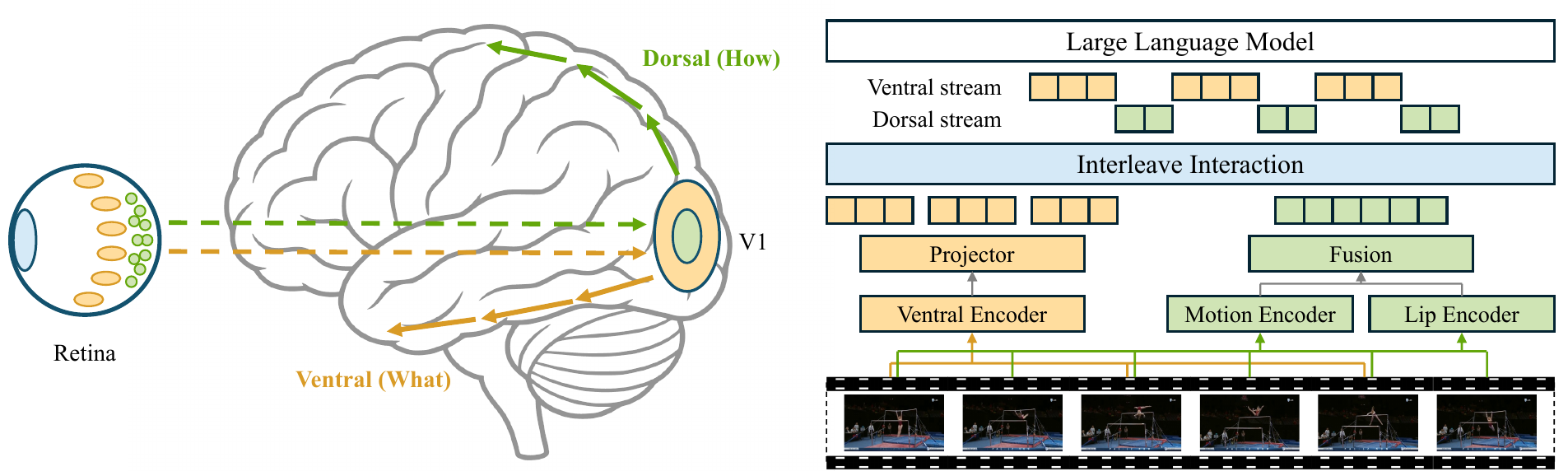}
    \caption{Overview of Dual Stream Visual Perception. \textbf{Left:} The human visual system processes visual signals from the retina and V1 along the ventral (``what'') pathway for semantic perception and the dorsal (``how'') pathway for motion perception. \textbf{Right:} Inspired by this mechanism, our framework pairs a sparsely sampled ventral stream with a densely sampled dorsal stream (via motion and lip encoders followed by compact fusion) and interleaves both streams chronologically for the LLM.}\label{fig:main}
\end{figure*}

\subsection{High-Frame-Rate Tasks}

Current mainstream video benchmarks \cite{zhou2025mlvu, fu2024video, wang2025lvbench, cheng2025video} primarily focus on high-level semantic comprehension, evaluating whether models can synthesize information across sparse static frames. In parallel, a distinct line of research investigates high-frame-rate video understanding, represented by fine-grained action recognition \cite{shao2020finegym, li2018resound} and lip reading \cite{afouras2018deep, afouras2018lrs3}. Rather than merely grasping global scene semantics, these tasks require models to track continuous frame-to-frame transitions and discern subtle temporal differences. To tackle such challenges, specialized models like AV-HuBERT \cite{shi2022learning} learn visual speech representations via self-supervised learning, while Auto-AVSR \cite{ma2023auto} further incorporates semi-supervised learning by leveraging automatic speech recognition models to assist lip reading. Meanwhile, within the Video-LLM paradigm, F-16 \cite{li2025improving} attempts to improve high-frame-rate video comprehension by feeding denser visual tokens into the language model.

\section{Methods}\label{sec:method}

To overcome the inherent tension between static semantic fidelity and high-frame-rate temporal resolution in existing single-stream Video-LLMs, we propose Dual Stream Visual Perception, as illustrated in \cref{fig:main}. Drawing inspiration from the ventral and dorsal pathways of the human visual cortex, our framework decouples video representation into a low-frame-rate ventral stream for rich spatial semantics and a high-frame-rate dorsal stream for rapid temporal dynamics. In the following subsections, we first detail the dual-rate encoding mechanism of both streams (\cref{sec:dual_encoding}), and then describe how the two streams are integrated and fed into the LLM (\cref{sec:stream_interaction}).

\subsection{Dual-Stream Visual Encoding}\label{sec:dual_encoding}

\paragraph{Dual-Rate Frame Sampling.}
Single-stream Video-LLMs sample frames at a single uniform rate, facing an unavoidable dilemma: sparse sampling loses rapid temporal variations, whereas dense sampling introduces severe spatial redundancy and prohibitive token overhead. To resolve this dilemma, we apply asymmetric dual-rate frame sampling to an arbitrary input video $\mathbf{V} = \{\mathbf{I}_1, \mathbf{I}_2, \dots, \mathbf{I}_N\}$ of $N$ frames. Specifically, because global scene context and object appearance evolve relatively slowly over time, we sample ventral frames at a sparse interval $k$, yielding $\{\mathbf{I}^{\mathrm{v}}_1, \mathbf{I}^{\mathrm{v}}_2, \dots, \mathbf{I}^{\mathrm{v}}_m\} = \{\mathbf{I}_k, \mathbf{I}_{2k}, \dots, \mathbf{I}_{mk}\}$. Simultaneously, to capture transient actions and rapid articulatory movements without missing intermediate transitions, we sample dorsal frames at a much denser interval $l \ll k$, yielding $\{\mathbf{I}^{\mathrm{d}}_1, \mathbf{I}^{\mathrm{d}}_2, \dots, \mathbf{I}^{\mathrm{d}}_n\} = \{\mathbf{I}_l, \mathbf{I}_{2l}, \dots, \mathbf{I}_{nl}\}$, where $N = mk = nl$. Notably, both streams process the sampled video frames directly without requiring any additional preprocessing.

\paragraph{Ventral Stream for Semantic Perception.}
Analogous to the human ventral pathway that specializes in object recognition and scene understanding, the ventral stream is designed to preserve high-resolution spatial appearance and semantic context. The sparsely sampled ventral frames are fed directly into the native semantic visual encoder $\mathrm{Enc}_\mathrm{v}$ and projector $\mathrm{Proj}_\mathrm{v}$ of the base Video-LLM to produce the ventral tokens $\mathbf{T}^{\mathrm{v}} = \{\mathbf{T}^{\mathrm{v}}_1, \mathbf{T}^{\mathrm{v}}_2, \dots, \mathbf{T}^{\mathrm{v}}_m\}$. Here, each frame is represented by $\mathbf{T}^{\mathrm{v}}_i \in \mathbb{R}^{d \times p}$, where $d$ denotes the hidden dimension of the LLM and $p$ represents the number of visual tokens per ventral frame, determined by the input spatial resolution. Formally, the ventral tokens of the $i$-th sampled frame are computed via \cref{eq:ventral}.
\begin{equation}\label{eq:ventral}
    \mathbf{T}^{\mathrm{v}}_i = \mathrm{Proj}_\mathrm{v}\big(\mathrm{Enc}_\mathrm{v}(\mathbf{I}^{\mathrm{v}}_i)\big), \quad 1 \le i \le m.
\end{equation}
Because the ventral stream operates at a low sampling rate, it can allocate a sufficient token budget $p$ per frame to retain fine-grained spatial details, providing reliable semantic anchors for the entire video.

\paragraph{Dorsal Stream for High-Frame-Rate Dynamics.}
Fundamentally, the ventral and dorsal streams differ in their pretraining nature and representational focus. The ventral encoder is predominantly pretrained for static image semantics without native spatio-temporal video modeling, rendering it insensitive to subtle frame-to-frame motion cues even at high frame rates. In contrast, to model the ``where/how'' dynamics analogous to the human dorsal pathway, we construct a dedicated dorsal stream built upon native video models that directly process the densely sampled temporal sequence $\{\mathbf{I}^{\mathrm{d}}_1, \dots, \mathbf{I}^{\mathrm{d}}_n\}$. Although such native video encoders are not explicitly aligned with high-level object or scene semantics, they naturally excel at capturing continuous motion and rapid temporal transitions. Recognizing that high-frame-rate video understanding encompasses both global physical actions and fine-grained facial articulation, we incorporate two complementary native video encoders: a motion encoder $\mathrm{Enc}_\mathrm{m}$ \cite{assran2025v} to capture holistic body and scene motion, and a lip encoder $\mathrm{Enc}_\mathrm{l}$ \cite{ma2023auto} to capture subtle lip and facial movements. Passing the dorsal frame sequence through both encoders yields motion features $\{\mathbf{F}^{\mathrm{m}}_1, \mathbf{F}^{\mathrm{m}}_2, \dots, \mathbf{F}^{\mathrm{m}}_n\} = \mathrm{Enc}_\mathrm{m}(\{\mathbf{I}^{\mathrm{d}}_1, \dots, \mathbf{I}^{\mathrm{d}}_n\})$ and lip features $\{\mathbf{F}^{\mathrm{l}}_1, \mathbf{F}^{\mathrm{l}}_2, \dots, \mathbf{F}^{\mathrm{l}}_n\} = \mathrm{Enc}_\mathrm{l}(\{\mathbf{I}^{\mathrm{d}}_1, \dots, \mathbf{I}^{\mathrm{d}}_n\})$.

To maximize token efficiency while preserving dense temporal cues, we introduce two compact aggregation designs when mapping these features into the LLM embedding space. First, we perform pairwise temporal merging by concatenating the features of every two consecutive dorsal frames within each modality before passing them through their respective projectors $\mathrm{Proj}_\mathrm{m}$ and $\mathrm{Proj}_\mathrm{l}$, which halves the dorsal sequence length while encoding local frame-to-frame transitions. Second, rather than concatenating the projected motion and lip tokens along the sequence dimension, we fuse them via element-wise addition into a single unified token per frame pair. This yields the compact dorsal tokens $\mathbf{T}^{\mathrm{d}} = \{\mathbf{T}^{\mathrm{d}}_1, \mathbf{T}^{\mathrm{d}}_2, \dots, \mathbf{T}^{\mathrm{d}}_{n/2}\}$, where each $\mathbf{T}^{\mathrm{d}}_j \in \mathbb{R}^{d \times 1}$ is defined in \cref{eq:dorsal}.
\begin{equation}\label{eq:dorsal}
\begin{aligned}
    \mathbf{T}^{\mathrm{d}}_j &= \mathrm{Proj}_\mathrm{m}\big(\mathrm{Concat}(\mathbf{F}^{\mathrm{m}}_{2j-1}, \mathbf{F}^{\mathrm{m}}_{2j})\big) \\
    &\quad + \mathrm{Proj}_\mathrm{l}\big(\mathrm{Concat}(\mathbf{F}^{\mathrm{l}}_{2j-1}, \mathbf{F}^{\mathrm{l}}_{2j})\big), \quad 1 \le j \le \frac{n}{2}.
\end{aligned}
\end{equation}
Through this design, each dorsal token occupies only a single token vector ($\mathbb{R}^{d \times 1}$) for every two frames, allowing the dorsal stream to track high-frame-rate dynamics across thousands of frames with minimal token overhead.

\subsection{Stream Interaction}\label{sec:stream_interaction}

In the human visual cortex, the ventral and dorsal pathways continuously exchange information so that dynamic cues are interpreted together with semantic object representations. Similarly, after obtaining the low-frame-rate ventral tokens $\mathbf{T}^{\mathrm{v}}$ and high-frame-rate dorsal tokens $\mathbf{T}^{\mathrm{d}}$, we organize them in chronological order so that the LLM can jointly attend to both streams along the temporal axis.

Specifically, we partition the dorsal tokens $\mathbf{T}^{\mathrm{d}}$ chronologically into $m$ groups corresponding to the $m$ ventral intervals, where each group contains $g = \frac{n}{2m} = \frac{k}{2l}$ consecutive dorsal tokens. Within each temporal segment $i$, the ventral token $\mathbf{T}^{\mathrm{v}}_i$ is concatenated with its corresponding group of $g$ dorsal tokens to form the integrated video tokens $\mathbf{T} = \{\mathbf{T}_1, \mathbf{T}_2, \dots, \mathbf{T}_m\}$, where each $\mathbf{T}_i \in \mathbb{R}^{d \times (p + g)}$ is formulated in \cref{eq:interleave}.
\begin{equation}\label{eq:interleave}
    \mathbf{T}_i = \mathrm{Concat}\big(\mathbf{T}^{\mathrm{v}}_i, \mathbf{T}^{\mathrm{d}}_{(i-1)g + 1}, \dots, \mathbf{T}^{\mathrm{d}}_{ig}\big), \quad 1 \le i \le m.
\end{equation}
By interleaving the two streams in temporal order, each $\mathbf{T}^{\mathrm{v}}_i$ provides the local scene context for the subsequent dorsal tokens $\mathbf{T}^{\mathrm{d}}_{(i-1)g + 1}, \dots, \mathbf{T}^{\mathrm{d}}_{ig}$, allowing the LLM to associate rapid motion and lip movements with their visual subjects while preserving fine-grained temporal ordering.

Finally, as expressed in \cref{eq:llm}, the integrated video tokens $\mathbf{T}$ are concatenated with the text instruction tokens $\mathbf{T}^{\mathrm{text}}$ and fed into the LLM for multimodal reasoning and response generation.
\begin{equation}\label{eq:llm}
    \mathbf{Y} = \mathrm{LLM}\big(\mathrm{Concat}(\mathbf{T}_1, \mathbf{T}_2, \dots, \mathbf{T}_m, \mathbf{T}^{\mathrm{text}})\big).
\end{equation}
Since $p \gg 1$ whereas each dorsal token has length $1$, incorporating the dorsal stream increases the token count per temporal segment only from $p$ to $p + g$, enabling high-frame-rate perception with modest computational overhead.
\section{Experimental Setup}\label{sec:setup}

\subsection{Implementation Details}

\paragraph{Model Configuration.}
We instantiate our framework using Qwen3-VL-8B \cite{bai2025qwen3} as the base Video-LLM, directly adopting its native visual encoder and projector for the ventral stream. For the dorsal stream, we employ V-JEPA 2 \cite{assran2025v} as the motion encoder $\mathrm{Enc}_{\mathrm m}$ and Auto-AVSR \cite{ma2023auto} as the lip encoder $\mathrm{Enc}_{\mathrm l}$. In terms of input sampling, the ventral stream samples frames at 4 FPS with a maximum of 64 frames and a maximum spatial resolution of $448 \times 448$, yielding up to 6,272 ventral tokens per video. The dorsal stream samples frames at 25 FPS with a maximum of 4,096 frames, producing at most 2,048 dorsal tokens after pairwise temporal merging. When the number of frames sampled at the target FPS exceeds the maximum limit in either stream, we instead uniformly sample frames up to the respective cap across the entire video.

\paragraph{Training Details.}
A key advantage of our framework is that all input videos are fed into the model directly without additional preprocessing. Since the original Auto-AVSR \cite{ma2023auto} requires extra mouth region-of-interest (ROI) cropping, we first adapt the lip encoder on the LRS2 pretraining subset \cite{afouras2018deep} without further preprocessing. After lip encoder pretraining, we integrate the dorsal encoders with the LLM while keeping all visual encoders frozen, optimizing only the motion projector $\mathrm{Proj}_{\mathrm m}$, the lip projector $\mathrm{Proj}_{\mathrm l}$, and LoRA \cite{hu2022lora} adapters (rank 64, $\alpha = 128$) on the LLM. The training data comprises a mixture of LLaVA-Video-178K \cite{zhang2024video}, the LRS2 training subset \cite{afouras2018deep}, and the F-16 dataset \cite{li2025improving}. All models are trained for 10,000 steps across 8 GPUs with a dynamic batch size of up to 32 per GPU per step. We use the AdamW \cite{kingma2014adam} optimizer with a peak learning rate of $1 \times 10^{-4}$, a 500-step linear warmup, and cosine decay. For a fair comparison, all baselines and ablations are trained under the exact same configuration and data mixture.

\subsection{Evaluation Benchmarks and Metrics}

We evaluate the final model across a diverse suite of benchmarks covering general video comprehension, fine-grained motion perception, and lip reading: Video-MME (Short) \cite{fu2024video} consisting of 300 videos with 900 QA pairs; three sports action benchmarks from F-16 \cite{li2025improving}, namely NBA and Diving \cite{li2018resound} (1,970 videos and 1,970 QA pairs each) as well as FineGym (Gym) \cite{shao2020finegym} (548 long videos with 3,876 QA pairs); and the LRS2 validation set \cite{afouras2018deep} containing 1,082 videos and QA pairs. Regarding evaluation metrics, we report standard accuracy on Video-MME (Short). Following the evaluation protocol of F-16 \cite{li2025improving}, we use the F1 score for NBA and event-level captioning accuracy for Gym and Diving. For lip reading on the LRS2 validation set, we report the Word Error Rate (WER).

\begin{figure*}[htbp]
    \centering
    \includegraphics[width=\linewidth]{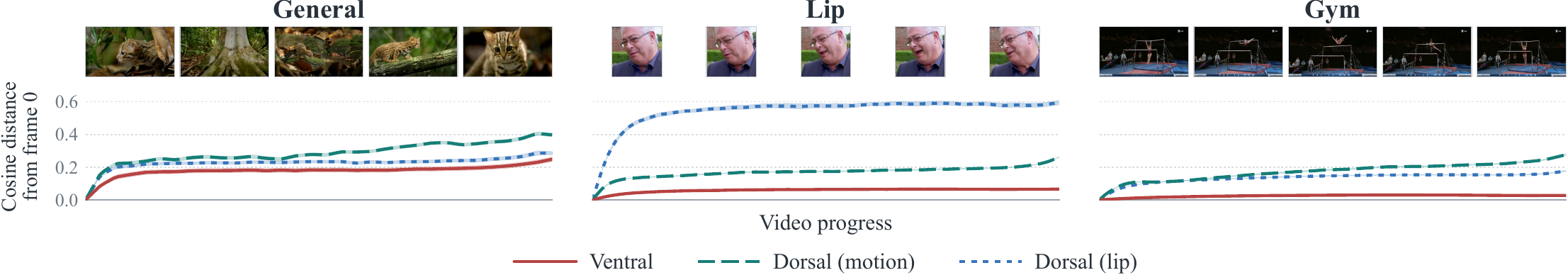}
    \caption{Feature dynamics across different visual encoders on General (Video-MME Short), Lip (LRS2), and Gym (FineGym) videos. \textbf{Top:} Representative frame sequences for each video type. \textbf{Bottom:} Cosine distance between each frame and the initial frame (frame 0) as a function of normalized video progress, showing the mean (curves) and 95\% confidence interval (shaded regions) across all test videos.}\label{fig:enc_comp}
\end{figure*}

\section{Results and Analysis}\label{sec:results}

\subsection{The Necessity of Dual Stream}

We first investigate the necessity of dual-stream visual perception by analyzing how the three visual encoders (\ie, the ventral encoder, the dorsal motion encoder, and the dorsal lip encoder) respond to different types of video dynamics across the full test sets of Video-MME (Short), LRS2, and Gym. To eliminate confounding factors such as background clutter and shot transitions and better isolate the intrinsic differences among the encoders, we extract localized sub-action clips (approximately 1 second each) rather than full untrimmed videos for Gym, and crop the mouth regions for Lip videos. For each encoder, we compute the cosine distance between the output representation of each frame and that of the initial frame, and visualize its trajectory along the normalized temporal axis in \cref{fig:enc_comp}.

On General videos with substantial scene and camera changes, all three encoders exhibit similar behaviors, with their cosine distances steadily increasing over time. However, on Lip and Gym videos where background context remains largely static, the cosine distance of the ventral encoder barely increases, remaining below $0.1$ and nearly flat throughout the video, indicating its inability to perceive rapid, fine-grained variations. In contrast, both dorsal encoders maintain clear upward trajectories as the video progresses (with the dorsal lip encoder showing particularly strong sensitivity on Lip videos and the dorsal motion encoder leading on Gym videos), demonstrating that static ventral encoders inherently fail to capture subtle temporal dynamics.

\begin{table*}[htbp]
    \centering
    \caption{Comparison of single-stream variants, simulated dual-rate baselines, and our Dual Stream framework across general and high-frame-rate video benchmarks. ``Max Tokens'' denotes the maximum number of visual tokens per video from the ventral and dorsal (or high-frame-rate) streams, respectively. ``VMME'', ``Gym'', and ``Lip'' denote Video-MME (Short), FineGym, and LRS2, respectively.}\label{tab:necessity}
    \begin{tabular}{lcccccc}
        \toprule
        \textbf{Method} & \textbf{Max Tokens} & \textbf{VMME} $\uparrow$ & \textbf{NBA} $\uparrow$ & \textbf{Diving} $\uparrow$ & \textbf{Gym} $\uparrow$ & \textbf{Lip} $\downarrow$ \\
        \midrule
        Ventral Only & $6272 + 0\phantom{000}$ & 76.2 & 92.9 & 82.0 & 46.9 & 110.9 \\
        F-16 \cite{li2025improving} & $9408 + 0\phantom{000}$ & 76.8 & 93.2 & 87.1 & 52.8 & 111.0 \\
        SlowFast-LLaVA \cite{xu2024slowfast} & $6272 + 3136$ & 76.2 & 91.2 & 88.1 & 52.8 & 113.2 \\
        Q-Former & $6272 + 2048$ & 76.7 & 92.5 & 80.7 & 39.7 & 111.6 \\
        Dorsal Only & $\phantom{000}0 + 2048$ & 46.7 & 88.0 & 90.3 & 78.2 & 40.3 \\
        \midrule
        \textbf{Dual Stream (Ours)} & $6272 + 2048$ & \textbf{77.1} & \textbf{93.6} & \textbf{91.5} & \textbf{82.6} & \textbf{38.5} \\
        \bottomrule
    \end{tabular}
\end{table*}

To further examine how these encoder-level differences manifest after connecting to the LLM, we evaluate six model configurations under controlled training data and token budgets in \cref{tab:necessity}: (1) \textbf{Ventral Only}, the standard single-stream Video-LLM with only the low-frame-rate ventral stream; (2) \textbf{F-16} \cite{li2025improving}, which samples dense ventral frames and merges intra-second visual tokens via an MLP; (3) \textbf{SlowFast-LLaVA} \cite{xu2024slowfast}, which pairs the low-frame-rate ventral stream with a high-frame-rate, spatially pooled ventral branch under a comparable token budget; (4) \textbf{Q-Former}, which uses a Q-Former to compress high-frame-rate ventral features into 2,048 tokens to mimic the dorsal token budget; (5) \textbf{Dorsal Only}, which removes the ventral stream and feeds only the fused dorsal tokens to the LLM; and (6) \textbf{Dual Stream}, our full model combining both streams.

As shown in \cref{tab:necessity}, relying on either stream alone leads to severe capability deficits. On one hand, \textbf{Dorsal Only} excels at fine-grained motion perception and lip reading, but suffers a drastic drop on Video-MME (46.7\%), confirming that native video encoders lack the high-level semantic representations needed for general video comprehension. On the other hand, \textbf{Ventral Only} performs well on general understanding but struggles on fine-grained actions (46.9\% on Gym) and completely fails on lip reading. More importantly, attempting to compensate for this limitation by modifying the sampling or compression strategy within the same static semantic encoder proves ineffective: although \textbf{F-16} and \textbf{SlowFast-LLaVA} consume even more visual tokens, they yield only modest gains on Diving and Gym, while \textbf{Q-Former} even degrades Gym accuracy to 39.7\%, and all three variants remain completely incapable of lip reading ($>110\%$ WER). This demonstrates that the mainstream single-encoder paradigm is fundamentally bottlenecked by its static image-semantic representation and cannot master high-frame-rate tasks merely by increasing frame density.

In contrast, our \textbf{Dual Stream} model not only integrates the strengths of both streams, but also exhibits mutual reinforcement across domains, simultaneously outperforming \textbf{Ventral Only} on general video understanding and surpassing \textbf{Dorsal Only} across all high-frame-rate benchmarks. This bidirectional gain further corroborates the synergy between semantic context and temporal dynamics, echoing the cooperative nature of the human ventral and dorsal pathways. Notably, on the NBA benchmark from F-16 \cite{li2025improving}, both streams independently achieve strong performance (92.9\% for \textbf{Ventral Only} and 88.0\% for \textbf{Dorsal Only}), resulting in a relatively modest gain when combined (93.6\%). This is because basketball events in NBA can be effectively resolved through two alternative perceptual routes: the dorsal stream can directly recognize actions and shot outcomes from continuous player movements and ball trajectories, whereas the ventral stream, even without fine-grained motion perception, can infer the same outcomes from static semantic and contextual shortcuts across sparse frames, such as court locations (\eg, the three-point line), ball-hoop proximity, scoreboard changes, or player and audience reactions. Unlike Diving, Gym, and LRS2 where static appearance offers minimal discriminative cues and high-frame-rate dynamics are indispensable, NBA allows either stream to largely solve the task on its own.

\subsection{Stream Interaction}

\begin{table}[htbp]
    \centering
    \setlength{\tabcolsep}{4.8pt}
    \caption{Comparison of different interaction paradigms between the ventral and dorsal streams.}\label{tab:interaction}
    \begin{tabular}{lccccc}
        \toprule
        \textbf{Method} & \textbf{VMME} & \textbf{NBA} & \textbf{Diving} & \textbf{Gym} & \textbf{Lip} \\
        \midrule
        Cross Merge & 44.8 & 75.0 & 84.3 & 33.7 & 92.6 \\
        Split & 77.0 & 93.3 & 90.2 & 80.2 & \textbf{37.2} \\
        \textbf{Interleave} & \textbf{77.1} & \textbf{93.6} & \textbf{91.5} & \textbf{82.6} & 38.5 \\
        \bottomrule
    \end{tabular}
\end{table}

We next investigate how different interaction mechanisms between the ventral and dorsal streams affect performance. In \cref{tab:interaction}, we compare three paradigms: (1) \textbf{Cross Merge}, which fuses dorsal tokens into ventral tokens within each segment via cross-attention into a single stream; (2) \textbf{Split}, which concatenates all ventral tokens before all dorsal tokens; and (3) \textbf{Interleave}, which interleaves ventral and dorsal tokens chronologically along the temporal axis.

As shown in \cref{tab:interaction}, \textbf{Cross Merge} severely degrades performance across all benchmarks, with VMME plunging to 44.8\%. Even though dorsal tokens are much fewer than ventral tokens, compressing them into the ventral sequence destroys fine-grained temporal cues and corrupts ventral semantics. This suggests that due to the representation gap between static semantic tokens and dynamic motion/lip tokens, directly fusing dorsal features into the ventral token space prior to the LLM easily induces feature interference, making it preferable to preserve both as separate token sequences. Meanwhile, \textbf{Split} retains each stream's basic capability but consistently underperforms \textbf{Interleave} on general and action benchmarks, as the lack of chronological alignment prevents the two streams from interacting along the timeline to reinforce each other's domain. The only exception is LRS2, where \textbf{Split} achieves a slightly lower WER: since LRS2 consists of short talking-head clips where static frames offer minimal semantic gain, keeping dorsal tokens contiguous slightly benefits pure lip reading.

\begin{table}[htbp]
    \centering
    \setlength{\tabcolsep}{4.8pt}
    \caption{Comparison of single-stream trained models (\textbf{Ventral/Dorsal Only}) and single-stream inference (\textbf{Input Ventral/Dorsal}).}\label{tab:single_input}
    \begin{tabular}{lccccc}
        \toprule
        \textbf{Method} & \textbf{VMME} & \textbf{NBA} & \textbf{Diving} & \textbf{Gym} & \textbf{Lip} \\
        \midrule
        Ventral Only & 76.2 & 92.9 & 82.0 & 46.9 & 110.9 \\
        Dorsal Only & 46.7 & 88.0 & 90.3 & 78.2 & 40.3 \\
        \midrule
        Input Ventral & 76.0 & 91.8 & 69.5 & 13.8 & 163.5 \\
        Input Dorsal & 43.4 & 0.2 & 78.0 & 57.1 & 39.4 \\
        \midrule
        \textbf{Dual Stream} & \textbf{77.1} & \textbf{93.6} & \textbf{91.5} & \textbf{82.6} & \textbf{38.5} \\
        \bottomrule
    \end{tabular}
\end{table}

To further probe cross-stream cooperation, we evaluate our dual-stream model by feeding only a single stream at inference (\textbf{Input Ventral} and \textbf{Input Dorsal}) and compare it with single-stream trained models in \cref{tab:single_input}. When given a single stream, the dual-stream model retains normal performance on tasks dominated by that stream (\eg, \textbf{Input Ventral} on VMME and NBA, or \textbf{Input Dorsal} on Lip), but drops sharply below single-stream trained counterparts on tasks requiring the missing stream or cross-stream coordination (\eg, \textbf{Input Ventral} drops to 13.8\% on Gym, while \textbf{Input Dorsal} drops to 57.1\% on Gym and collapses to 0.2\% on NBA). Specifically, inspecting \textbf{Input Dorsal} on NBA reveals that the model degenerates into predicting a missed shot for almost every clip regardless of whether the basket is made, indicating that during dual-stream training it offloads the spatial verification of scoring outcomes to the ventral stream. Thus, much like the human visual cortex, our model learns a cooperative division of labor rather than treating the two streams as independent predictors, so removing either stream at test time disrupts this synergy.

\subsection{Design of Dorsal Stream}

\begin{table}[htbp]
    \centering
    \setlength{\tabcolsep}{4.8pt}
    \caption{Ablation study on the design choices of the dorsal stream.}\label{tab:dorsal}
    \begin{tabular}{lccccc}
        \toprule
        \textbf{Method} & \textbf{VMME} & \textbf{NBA} & \textbf{Diving} & \textbf{Gym} & \textbf{Lip} \\
        \midrule
        Ventral Only & 76.2 & 92.9 & 82.0 & 46.9 & 110.9 \\
        w/o Lip & 76.9 & 92.3 & 91.4 & 81.3 & 112.0 \\
        w/o Motion & 76.7 & 92.0 & 82.2 & 45.1 & \textbf{35.9} \\
        \midrule
        w/o Add & 77.2 & 93.4 & 91.5 & 80.0 & 36.1 \\
        w/o Merge & \textbf{78.1} & 92.1 & \textbf{92.5} & 80.9 & 38.7 \\
        Merge 4 & 76.8 & 92.9 & 90.7 & 78.8 & 40.3 \\
        Merge 8 & 76.4 & 92.6 & 87.0 & 61.2 & 44.9 \\
        \midrule
        \textbf{Dual Stream} & 77.1 & \textbf{93.6} & 91.5 & \textbf{82.6} & 38.5 \\
        \bottomrule
    \end{tabular}
\end{table}

We further ablate the internal components and token compression strategies of the dorsal stream in \cref{tab:dorsal}. Specifically, besides the \textbf{Ventral Only} baseline, we evaluate two modality variants that retain only one dorsal encoder (\textbf{w/o Lip} with only the motion encoder, and \textbf{w/o Motion} with only the lip encoder), as well as four token aggregation variants: \textbf{w/o Add} (8,192 dorsal tokens), which removes both pairwise temporal merging and element-wise addition; \textbf{w/o Merge} (4,096 tokens), which retains addition without temporal merging; and \textbf{Merge 4} (1,024 tokens) and \textbf{Merge 8} (512 tokens), which expand the merging window from two frames to four and eight frames, respectively.

As shown in \cref{tab:dorsal}, each dorsal encoder makes a decisive contribution to its specialized high-frame-rate domain: \textbf{w/o Lip} boosts fine-grained action recognition to the level of the full model while failing on lip reading, whereas \textbf{w/o Motion} excels on lip reading (35.9\% WER) without improving physical action understanding. At the same time, both variants improve general video comprehension over \textbf{Ventral Only} on VMME, and combining them yields further gains. Since general videos contain diverse dynamic cues ranging from physical movements to speaker expressions and dialogue states, both dorsal encoders provide complementary temporal information for holistic video understanding.

Regarding token fusion, comparing \textbf{w/o Add} with \textbf{w/o Merge} and \textbf{Dual Stream} reveals an intriguing contrast with \cref{tab:interaction}: while directly compressing dorsal tokens into the ventral stream via \textbf{Cross Merge} suffers from severe representation interference, summing the projected motion and lip tokens within the dorsal stream causes no mutual interference and even outperforms the unmerged \textbf{w/o Add} on NBA and Gym. We attribute this compatibility to two factors. First, both dorsal encoders are native video models operating synchronously at 25 FPS, making their features naturally aligned along the temporal axis. Second, global body motion and localized lip articulation capture distinct spatial scales that rarely conflict within the same video, allowing their projectors $\mathrm{Proj}_{\mathrm m}$ and $\mathrm{Proj}_{\mathrm l}$ to easily map them into nearly orthogonal subspaces of the LLM embedding space while halving the dorsal sequence length to alleviate attention dispersion.

Finally, varying the temporal merging window highlights a clear critical threshold in temporal resolution. At a 25 FPS sampling rate, pairwise merging in \textbf{Dual Stream} (2,048 dorsal tokens) corresponds to a token frequency of 12.5 Hz (80 ms per token), cutting the dorsal token budget by $4\times$ relative to \textbf{w/o Add} while retaining sufficient temporal granularity to resolve rapid gymnastic maneuvers and individual lip visemes. Expanding the window to four frames in \textbf{Merge 4} (160 ms per token) approaches the duration of individual phonemes and sub-actions, leading to a noticeable performance decline. Further expanding it to eight frames in \textbf{Merge 8} (320 ms per token, $\sim$3.1 Hz) reduces the effective temporal rate below even the 4 FPS ventral stream; squeezing multiple distinct lip transitions or action phases into a single linear projection induces severe temporal aliasing, causing fine-grained perception to collapse (61.2\% on Gym and 44.9\% WER on Lip). Balancing token efficiency and perceptual fidelity, we adopt pairwise merging with element-wise addition by default.

\subsection{Design of Ventral Stream}

\begin{table}[htbp]
    \centering
    \setlength{\tabcolsep}{3.2pt}
    \caption{Comparison of different spatial resolutions and frame counts under a fixed ventral token budget (6,272 tokens), with (frames, resolution) in parentheses.}\label{tab:ventral_res}
    \begin{tabular}{lccccc}
        \toprule
        \textbf{Method} & \textbf{VMME} & \textbf{NBA} & \textbf{Diving} & \textbf{Gym} & \textbf{Lip} \\
        \midrule
        Ventral (256, 224) & 76.4 & 92.9 & 77.5 & 53.8 & 111.7 \\
        Ventral (64, 448) & 76.2 & 92.9 & 82.0 & 46.9 & 110.9 \\
        \midrule
        Dual (256, 224) & 76.7 & 90.9 & 90.7 & 80.3 & 39.5 \\
        Dual (64, 448) & \textbf{77.1} & \textbf{93.6} & \textbf{91.5} & \textbf{82.6} & \textbf{38.5} \\
        \bottomrule
    \end{tabular}
\end{table}

Finally, we investigate the design of the ventral stream through two sets of experiments. First, under a fixed ventral token budget of 6,272 tokens, we examine the trade-off between spatial resolution and frame count by comparing our default 64-frame, $448 \times 448$ setting against a 256-frame, $224 \times 224$ setting that increases the frame count $4\times$ while halving the spatial resolution (\cref{tab:ventral_res}). In the single-stream setting, trading spatial resolution for denser frames in \textbf{Ventral (256, 224)} yields mixed results with a slight overall improvement: although lower spatial resolution hurts Diving, denser frame sampling improves both VMME and long untrimmed Gym videos (from 46.9\% to 53.8\%) while maintaining NBA performance. In the dual-stream setting, however, the opposite trend emerges: \textbf{Dual (256, 224)} brings no benefit on any benchmark and consistently underperforms \textbf{Dual (64, 448)} across all tasks. Because the dorsal stream already supplies continuous high-frame-rate dynamics, increasing the ventral frame count provides redundant temporal cues while its reduced spatial resolution compromises fine-grained visual appearance. This contrast between single-stream and dual-stream behaviors further validates the division of labor in our framework: once temporal dynamics are offloaded to the dorsal stream, the ventral stream should prioritize high spatial resolution ($448 \times 448$) at a moderate frame rate (64 frames) to provide clear semantic context.

\begin{table}[htbp]
    \centering
    \setlength{\tabcolsep}{4.8pt}
    \caption{Robustness under extremely low ventral frame counts (reducing from 64 to 16 and 4 frames) at a fixed $448 \times 448$ spatial resolution.}\label{tab:ventral_frames}
    \begin{tabular}{lccccc}
        \toprule
        \textbf{Method} & \textbf{VMME} & \textbf{NBA} & \textbf{Diving} & \textbf{Gym} & \textbf{Lip} \\
        \midrule
        Ventral 64 & 76.2 & 92.9 & 82.0 & 46.9 & 110.9 \\
        Dual 64 & \textbf{77.1} & \textbf{93.6} & \textbf{91.5} & \textbf{82.6} & \textbf{38.5} \\
        \midrule
        Ventral 16 & 69.7 & 92.2 & 80.5 & 32.9 & 110.7 \\
        Dual 16 & \textbf{71.9} & \textbf{92.4} & \textbf{91.9} & \textbf{71.7} & \textbf{39.6} \\
        \midrule
        Ventral 4 & 58.9 & 86.9 & 63.6 & 29.5 & 110.8 \\
        Dual 4 & \textbf{63.1} & \textbf{89.7} & \textbf{90.1} & \textbf{53.5} & \textbf{38.3} \\
        \bottomrule
    \end{tabular}
\end{table}

Second, we push the ventral stream into an extremely low-frame-rate regime by drastically reducing the ventral frame count from 64 (6,272 tokens) down to 16 (1,568 tokens) and even 4 frames (392 tokens, amounting to only four isolated static snapshots across an entire video) at a fixed $448 \times 448$ spatial resolution (\cref{tab:ventral_frames}). Under such extreme sparse sampling, the single-stream model (\textbf{Ventral 16} and \textbf{Ventral 4}) suffers a severe performance degradation across both general and action benchmarks, as a handful of static frames loses nearly all temporal continuity. In contrast, our dual-stream model exhibits strong robustness to extreme frame reduction: not only does \textbf{Dual} outperform \textbf{Ventral} in every group, but its relative advantage also widens substantially as the ventral frame count decreases (for instance, as the frame count drops from 64 to 16 and 4, the gain on VMME expands from $+0.9\%$ to $+2.2\%$ and $+4.2\%$, and on Diving from $+9.5\%$ to $+11.4\%$ and $+26.5\%$). Remarkably, even in the extreme 4-frame setting, \textbf{Dual 4} still maintains competitive performance across high-frame-rate tasks, surpassing the 64-frame single-stream baseline (\textbf{Ventral 64}) on Diving, Gym, and Lip while using $16\times$ fewer ventral tokens. This demonstrates that with the dorsal stream continuously tracking high-frame-rate dynamics, the ventral stream does not need dense temporal coverage; even under extremely low ventral frame rates where only a few sparse static anchors are available, the dorsal stream can effectively bridge the temporal gaps. Meanwhile, reducing ventral frames affects long, multi-event untrimmed videos in Gym more noticeably than short, single-event clips in Diving and Lip, as longer videos naturally require more periodic semantic anchors along the timeline.

\section{Conclusion}\label{sec:conclusion}

In this paper, we address the fundamental limitation of mainstream single-stream Video-LLMs on high-frame-rate video understanding by proposing Dual Stream Visual Perception. Inspired by the ventral and dorsal pathways of the human visual cortex, our framework complements the low-frame-rate semantic ventral stream with a dedicated high-frame-rate dorsal stream built upon native motion and lip video encoders. Without requiring any additional preprocessing, the dorsal stream aggregates continuous dynamics into compact tokens via pairwise temporal merging and element-wise addition, which are chronologically interleaved with ventral tokens to enable cross-stream interaction within the LLM. Extensive analyses and controlled experiments demonstrate that our dual-stream paradigm achieves mutual reinforcement across general video comprehension, fine-grained action recognition, and lip reading. Moreover, our empirical findings confirm that the learned model behaviors closely mirror the functional specialization, cross-stream synergy, and spatial-temporal division of labor of the human visual system, allowing the ventral stream to focus on high spatial resolution while maintaining strong robustness even under extremely low ventral frame rates.

\section*{LLM Usage Statement}

In preparing this work, we used LLMs to assist with manuscript writing and polishing, a small portion of experimental design, and the majority of code implementation. We have reviewed all AI-assisted work. For example, we checked the polished texts word by word to ensure they still maintain our original intention and the key facts are correct. We take responsibility for the final content of this work, including text, claims, or artifacts produced with the aid of generative AI.

\
{
    \small
    \bibliographystyle{ieeenat_fullname}
    \bibliography{main}

@String(CVPR= {IEEE Conf. Comput. Vis. Pattern Recog.})

@String(ICCV= {Int. Conf. Comput. Vis.})

@String(ECCV= {Eur. Conf. Comput. Vis.})

@String(ICASSP=	{ICASSP})

@String(ICLR = {Int. Conf. Learn. Represent.})

@String(CVPR  = {CVPR})

@String(ICCV  = {ICCV})

@String(ECCV  = {ECCV})

@String(ICLR  = {ICLR})

@article{goodale1992separate,
  title={{Separate visual pathways for perception and action}},
  author={Goodale, Melvyn A and Milner, A David},
  journal={Trends in Neurosciences},
  year={1992}
}

@article{klein2023distinct,
  title={{Distinct Neural Components of Visually Guided Grasping during Planning and Execution}},
  author={Klein, Lina K and Maiello, Guido and Stubbs, Kevin and Proklova, Daria and Chen, Juan and Paulun, Vivian C and Culham, Jody C and Fleming, Roland W},
  journal={The Journal of Neuroscience},
  year={2023}
}

@article{goodale1994separate,
  title={{Separate neural pathways for the visual analysis of object shape in perception and prehension}},
  author={Goodale, Melvyn A and Meenan, John Paul and B{\"u}lthoff, Heinrich H and Nicolle, David A and Murphy, Kelly J and Racicot, Carolynn I},
  journal={Current Biology},
  year={1994},
}

@article{medina2020impairments,
  title={{Impairments in action and perception after right intraparietal damage}},
  author={Medina, Jared and Jax, Steven A and Coslett, H Branch},
  journal={Cortex},
  year={2020},
}

@article{assran2025v,
  title={{V-JEPA 2: Self-Supervised Video Models Enable Understanding, Prediction and Planning}},
  author={Assran, Mido and Bardes, Adrien and Fan, David and Garrido, Quentin and Howes, Russell and Muckley, Matthew and Rizvi, Ammar and Roberts, Claire and Sinha, Koustuv and Zholus, Artem and others},
  journal={arXiv preprint arXiv:2506.09985},
  year={2025}
}

@inproceedings{ma2023auto,
  title={{Auto-AVSR: Audio-Visual Speech Recognition with Automatic Labels
}},
  author={Ma, Pingchuan and Haliassos, Alexandros and Fernandez-Lopez, Adriana and Chen, Honglie and Petridis, Stavros and Pantic, Maja},
  booktitle={Proc. ICASSP},
  year={2023},
  address={Rhodes Island}
}

@article{an2026llava,
  title={{LLaVA-OneVision-2: Towards Next-Generation Perceptual Intelligence
}},
  author={An, Xiang and Xie, Yin and Tang, Feilong and Yan, Yunyao and Tan, Huajie and Zhu, Didi and Chen, Changrui and Zhao, Xiuwei and Qin, Bin and Yang, Kaicheng and others},
  journal={arXiv preprint arXiv:2605.25979},
  year={2026}
}

@article{xu2024slowfast,
  title={{SlowFast-LLaVA: A Strong Training-Free Baseline for Video Large Language Models
}},
  author={Xu, Mingze and Gao, Mingfei and Gan, Zhe and Chen, Hong-You and Lai, Zhengfeng and Gang, Haiming and Kang, Kai and Dehghan, Afshin},
  journal={arXiv preprint arXiv:2407.15841},
  year={2024}
}

@inproceedings{hong2025motionbench,
  title={{MotionBench: Benchmarking and Improving Fine-grained Video Motion Understanding for Vision Language Models}},
  author={Hong, Wenyi and Cheng, Yean and Yang, Zhuoyi and Wang, Weihan and Wang, Lefan and Gu, Xiaotao and Huang, Shiyu and Dong, Yuxiao and Tang, Jie},
  booktitle={Proc. CVPR},
  year={2025},
  address={Nashville}
}

@inproceedings{zhou2025mlvu,
  title={{MLVU: Benchmarking Multi-task Long Video Understanding}},
  author={Zhou, Junjie and Shu, Yan and Zhao, Bo and Wu, Boya and Liang, Zhengyang and Xiao, Shitao and Qin, Minghao and Yang, Xi and Xiong, Yongping and Zhang, Bo and others},
  booktitle={Proc. CVPR},
  year={2025},
  address={Nashville}
}

@inproceedings{wang2025lvbench,
  title={{LVBench: An Extreme Long Video Understanding Benchmark}},
  author={Wang, Weihan and He, Zehai and Hong, Wenyi and Cheng, Yean and Zhang, Xiaohan and Qi, Ji and Ding, Ming and Gu, Xiaotao and Huang, Shiyu and Xu, Bin and others},
  booktitle={Proc. ICCV},
  year={2025},
  address={Hawaii}
}

@inproceedings{shi2022learning,
  title={{Learning Audio-Visual Speech Representation by Masked Multimodal Cluster Prediction}},
  author={Shi, Bowen and Hsu, Wei-Ning and Lakhotia, Kushal and Mohamed, Abdelrahman},
  booktitle={Proc. ICLR},
  year={2022}
}

@article{afouras2018deep,
  title={{Deep Audio-Visual Speech Recognition
}},
  author={Afouras, Triantafyllos and Chung, Joon Son and Senior, Andrew and Vinyals, Oriol and Zisserman, Andrew},
  journal={IEEE TPAMI},
  year={2018}
}

@article{afouras2018lrs3,
  title={{LRS3-TED: a large-scale dataset for visual speech recognition}},
  author={Afouras, Triantafyllos and Chung, Joon Son and Zisserman, Andrew},
  journal={arXiv preprint arXiv:1809.00496},
  year={2018}
}

@inproceedings{shao2020finegym,
  title={{FineGym: A Hierarchical Video Dataset for Fine-Grained Action Understanding}},
  author={Shao, Dian and Zhao, Yue and Dai, Bo and Lin, Dahua},
  booktitle={Proc. CVPR},
address={Seattle},
  year={2020}
}

@inproceedings{li2018resound,
  title={{RESOUND: Towards Action Recognition
without Representation Bias}},
  author={Li, Yingwei and Li, Yi and Vasconcelos, Nuno},
  booktitle={Proc. ECCV},
  year={2018},
  address={Munich}
}

@inproceedings{radford2021learning,
  title={{Learning Transferable Visual Models From Natural Language Supervision}},
  author={Radford, Alec and Kim, Jong Wook and Hallacy, Chris and Ramesh, Aditya and Goh, Gabriel and Agarwal, Sandhini and Sastry, Girish and Askell, Amanda and Mishkin, Pamela and Clark, Jack and others},
  booktitle={Proc. ICML},
  year={2021}
}

@inproceedings{zhai2023sigmoid,
  title={{Sigmoid Loss for Language Image Pre-Training}},
  author={Zhai, Xiaohua and Mustafa, Basil and Kolesnikov, Alexander and Beyer, Lucas},
  booktitle={Proc. ICCV},
  year={2023},
  address={Paris}
}

@article{tschannen2025siglip,
  title={{SigLIP 2: Multilingual Vision-Language Encoders with Improved Semantic Understanding, Localization, and Dense Features}},
  author={Tschannen, Michael and Gritsenko, Alexey and Wang, Xiao and Naeem, Muhammad Ferjad and Alabdulmohsin, Ibrahim and Parthasarathy, Nikhil and Evans, Talfan and Beyer, Lucas and Xia, Ye and Mustafa, Basil and others},
  journal={arXiv preprint arXiv:2502.14786},
  year={2025}
}

@inproceedings{kingma2014adam,
  title={{Adam: A Method for Stochastic Optimization}},
  author={Kingma, Diederik P and Ba, Jimmy},
  booktitle={Proc. ICLR},
  year={2015},
  address = {San Diego}
}

@inproceedings{feichtenhofer2019slowfast,
  title={{SlowFast Networks for Video Recognition}},
  author={Feichtenhofer, Christoph and Fan, Haoqi and Malik, Jitendra and He, Kaiming},
  booktitle={Proc. ICCV},
  year={2019},
  address = {Seoul},
}

@inproceedings{chung2025unifying,
  title={{Unifying Specialized Visual Encoders for Video Language Models}},
  author={Chung, Jihoon and Zhu, Tyler and Saez-Diez, Max Gonzalez and Niebles, Juan Carlos and Zhou, Honglu and Russakovsky, Olga},
  booktitle={Proc. ICML},
  year={2025},
  address={Vancouver}
}

@article{xu2025qwen3,
  title={{Qwen3-Omni Technical Report}},
  author={Xu, Jin and Guo, Zhifang and Hu, Hangrui and Chu, Yunfei and Wang, Xiong and He, Jinzheng and Wang, Yuxuan and Shi, Xian and He, Ting and Zhu, Xinfa and others},
  journal={arXiv preprint arXiv:2509.17765},
  year={2025}
}

@article{bai2025qwen3,
  title={{Qwen3-VL Technical Report}},
  author={Bai, Shuai and Cai, Yuxuan and Chen, Ruizhe and Chen, Keqin and Chen, Xionghui and Cheng, Zesen and Deng, Lianghao and Ding, Wei and Gao, Chang and Ge, Chunjiang and others},
  journal={arXiv preprint arXiv:2511.21631},
  year={2025}
}

@article{tang2025video,
  title={{video-SALMONN 2: Caption-Enhanced Audio-Visual Large Language Models}},
  author={Tang, Changli and Li, Yixuan and Yang, Yudong and Zhuang, Jimin and Sun, Guangzhi and Li, Wei and Ma, Zejun and Zhang, Chao},
  journal={arXiv preprint arXiv:2506.15220},
  year={2025}
}

@article{zhang2025videollama,
  title={{VideoLLaMA 3: Frontier Multimodal Foundation Models for Image and Video Understanding}},
  author={Zhang, Boqiang and Li, Kehan and Cheng, Zesen and Hu, Zhiqiang and Yuan, Yuqian and Chen, Guanzheng and Leng, Sicong and Jiang, Yuming and Zhang, Hang and Li, Xin and others},
  journal={arXiv preprint arXiv:2501.13106},
  year={2025}
}

@article{zhang2024video,
  title={{Video Instruction Tuning with Synthetic Data}},
  author={Zhang, Yuanhan and Wu, Jinming and Li, Wei and Li, Bo and Ma, Zejun and Liu, Ziwei and Li, Chunyuan},
  journal={arXiv preprint arXiv:2410.02713},
  year={2024}
}

@article{li2024llavaov,
  title={{LLaVA-OneVision: Easy Visual Task Transfer}},
  author={Li, Bo and Zhang, Yuanhan and Guo, Dong and Zhang, Renrui and Li, Feng and Zhang, Hao and Zhang, Kaichen and Zhang, Peiyuan and Li, Yanwei and Liu, Ziwei and others},
  journal={arXiv preprint arXiv:2408.03326},
  year={2024}
}

@article{sun2025video,
  title={{video-SALMONN S: Memory-Enhanced Streaming Audio-Visual LLM}},
  author={Sun, Guangzhi and Li, Yixuan and Wu, Xiaodong and Yang, Yudong and Li, Wei and Ma, Zejun and Zhang, Chao},
  journal={arXiv preprint arXiv:2510.11129},
  year={2025}
}

@inproceedings{li2025improving,
  title={{Improving LLM Video Understanding with 16 Frames Per Second}},
  author={Li, Yixuan and Tang, Changli and Zhuang, Jimin and Yang, Yudong and Sun, Guangzhi and Li, Wei and Ma, Zejun and Zhang, Chao},
  booktitle={Proc. ICML},
  year={2025},
  address={Vancouver}
}

@article{liu2024nvila,
  title={{NVILA: Efficient Frontier Visual Language Models}},
  author={Liu, Zhijian and Zhu, Ligeng and Shi, Baifeng and Zhang, Zhuoyang and Lou, Yuming and Yang, Shang and Xi, Haocheng and Cao, Shiyi and Gu, Yuxian and Li, Dacheng and others},
  journal={arXiv preprint arXiv:2412.04468},
  year={2024}
}

@article{qin2025video,
  title={{Video-XL-2: Towards Very Long-Video Understanding Through Task-Aware KV Sparsification}},
  author={Qin, Minghao and Liu, Xiangrui and Liang, Zhengyang and Shu, Yan and Yuan, Huaying and Zhou, Juenjie and Xiao, Shitao and Zhao, Bo and Liu, Zheng},
  journal={arXiv preprint arXiv:2506.19225},
  year={2025}
}

@inproceedings{chen2025avocado,
  title={{AVoCaDO: An Audiovisual Video Captioner Driven by Temporal Orchestration}},
  author={Chen, Xinlong and Ding, Yue and Lin, Weihong and Hua, Jingyun and Yao, Linli and Shi, Yang and Li, Bozhou and Zhang, Yuanxing and Liu, Qiang and Wan, Pengfei and others},
  booktitle={Proc. ICLR},
address={Rio de Janeiro},
  year={2026},
}

@inproceedings{
    hu2022lora,
    title={{LoRA: Low-Rank Adaptation of Large Language Models}},
    author={Edward J. Hu and Yelong Shen and Phillip Wallis and Zeyuan Allen-Zhu and Yuanzhi Li and Shean Wang and Lu Wang and Weizhu Chen},
    booktitle={Proc. ICLR},
    year={2022},
}

@article{cheng2025video,
  title={{Video-Holmes: Can MLLM Think Like Holmes for Complex Video Reasoning?}},
  author={Cheng, Junhao and Ge, Yuying and Wang, Teng and Ge, Yixiao and Liao, Jing and Shan, Ying},
  journal={arXiv preprint arXiv:2505.21374},
  year={2025}
}

@inproceedings{fu2024video,
  title={{Video-MME: The First Ever Comprehensive Evaluation Benchmark of Multi-modal LLMs in Video Analysis}},
  author={Fu, Chaoyou and Dai, Yuhan and Luo, Yondong and Li, Lei and Ren, Shuhuai and Zhang, Renrui and Wang, Zihan and Zhou, Chenyu and Shen, Yunhang and Zhang, Mengdan and others},
  booktitle={Proc. CVPR},
  year={2025},
  address={Nashville TN}
}
}


\end{document}